\documentclass[pdflatex,sn-nature]{sn-jnl}

\usepackage{graphicx}
\usepackage{multirow}
\usepackage{amsmath,amssymb,amsfonts}
\usepackage{booktabs}
\usepackage{xcolor}
\usepackage{manyfoot}

\begin{document}

\title[Calibrated uncertainty for solid-electrolyte discovery]{Calibrated uncertainty for the discovery of superionic solid electrolytes: a regime-routed cascade on a multimodal pretrained model}

\author*[1,2]{\fnm{Igor Gabriel Ito} \sur{Iwakiri}}\email{igor@iwakiri.eu}\email{igor.g.i.iwakiri@ntnu.no}
\author[3]{\fnm{Rafael} \sur{Bessa Loureiro}}
\author[2]{\fnm{Nuno M.} \sur{Delgado}}
\author[3,4]{\fnm{Erick Giovani Sperandio} \sur{Nascimento}}
\author[1]{\fnm{Idelfonso B. R.} \sur{Nogueira}}

\affil*[1]{\orgdiv{Chemical Engineering Department}, \orgname{Norwegian University of Science and Technology}, \orgaddress{\street{Gl\o{}shaugen}, \city{Trondheim}, \country{Norway}}}
\affil[2]{\orgname{Simoldes Pl\'asticos}, \orgaddress{\street{R. Comendador Ant\'onio da Silva Rodrigues 165}, \postcode{3720-502}, \city{Oliveira de Azem\'eis}, \country{Portugal}}}
\affil[3]{\orgdiv{Surrey Institute for People-Centred AI, School of Computer Science and Electronic Engineering, Faculty of Engineering and Physical Sciences}, \orgname{University of Surrey}, \orgaddress{\postcode{GU2 7XH}, \city{Guildford}, \country{UK}}}
\affil[4]{\orgdiv{Stricto Sensu Department}, \orgname{SENAI CIMATEC University}, \orgaddress{\postcode{41650-010}, \city{Salvador}, \country{Brazil}}}

\abstract{Machine-learning surrogates can triage the search space of solid electrolytes.
A surrogate trusted with discovery decisions must generalise from composition and available structure, and report uncertainty that a decision can use.
Here we couple a multimodal pretrained model to a regime-routed cascade that outputs calibrated ionic-conductivity ($\sigma$) estimates, and ask how much model a search needs by setting the cascade beside simpler models at each step.
Trained on 1{,}103 measurements of lithium electrolytes, the cascade and a single-stage baseline with the same losses reach the same point accuracy ($R^2$ 0.61 vs.\ 0.62), and both rank unseen compositions of known families: at room temperature, the $10\%$ ranked first hold five times the base rate of fast conductors ($\sigma\geq10^{-3}$~S\,cm$^{-1}$).
The mean of the five nearest known compositions ranks about as well.
The cascade's advantage is in its intervals.
On the rows that each model ranks first, its native $90\%$ intervals are 2.5 decades wide, against 3.5 for the baseline's and 3.4 for a quantile forest's, at a coverage of at least $96\%$ with every interval centred in the same way.
A discovery loop built on these intervals recovers fast conductors at 2.1$\times$ the random-screening rate (95\% CI 2.0--2.1$\times$), and at 1.3$\times$ (1.1--1.5$\times$) for chemical families absent from the starting labels.
A single-stage surrogate drives the loop about as fast, so what the cascade adds is the interval that each candidate carries.
The pretrained model can read a crystal structure where one is available: its MACE, ORB and descriptor inputs raise a single-stage model's $R^2$ from 0.48 to 0.55 on the 215 rows that have them (95\% CI of the gain $-0.02$ to $0.19$), and on unseen compositions no gain is measured yet.
Within known families, simple models already choose well which candidate to test first.
The cascade adds a narrower range on those candidates, and the pretrained model a way to use structures, whose value can grow as databases gain them.\par\smallskip\noindent \textbf{Scientific contribution:} On the rows ranked first as fast conductors, the regime-routed cascade natively gives $90\%$ intervals about one decade narrower than those of two baselines. For active learning on solid electrolytes, we measure what such models can tell a search: which candidate to test first, and only roughly what its conductivity will be. Every conductivity-side result regenerates from the released reproduction package.}


\maketitle

\section{Introduction}\label{sec:intro}
Solid-state batteries promise higher energy density and better safety than today's liquid-electrolyte cells, but finding an electrolyte material that fulfills the technology needs is still a bottleneck~\cite{janek2016ssb,famprikis2019electrolytes}. A usable candidate must be both thermodynamically accessible and a superionic (or fast-ion) conductor, and the materials that satisfy both are rare within a combinatorially vast chemical space. High-entropy, multi-cation frameworks have recently emerged as a general lever on ionic conductivity~\cite{zeng2022highentropy}, while fast-conducting, processable electrolytes remain an unmet need in solid-state battery development~\cite{janek2023challenges}. Computational discovery therefore proceeds through two gates, owned by two different model classes. The stability gate is increasingly well served. Universal machine-learning interatomic potentials (MACE, ORB and related foundation models~\cite{batatia2023macemp,neumann2024orb}) now triage candidates against density-functional theory at scale. This ecosystem has produced millions of new predicted-stable structures~\cite{merchant2023gnome} and a mature benchmark culture to rank its models~\cite{riebesell2025matbench}. What remains is the harder, data-scarce gate: deciding which stable candidates actually conduct. That is the gate we address.

Machine-learning surrogates for ionic conductivity ($\sigma$) have largely been framed as a prediction contest. Screening studies shortlist candidate conductors from structure or composition~\cite{sendek2017holistic,sendek2019machine,zhang2019unsupervised}. Outside electrolytes, deep neural networks have been coupled to optimisers so that an adsorbent is selected together with the operating conditions of its process~\cite{Regufe2021adsorption,Nogueira2022nested}. Regression models chase the lowest error on curated corpora. They range from transfer-learned composition models trained on the 820-entry Liverpool database~\cite{hargreaves2022liverpool} to a phonon-informed specialist reaching $R^2=0.71$ on 45 conductors~\cite{kim2024phonon}. Physics-based screens now estimate $\sigma$ directly from machine-learned potential-energy surfaces at a small fraction of \emph{ab initio} cost~\cite{maevskiy2025pes}. Progress along this axis is real. But the axis is measured almost exclusively in point error. The first public leaderboard for experimental $\sigma$ prediction~\cite{therrien2026obelix} already shows the strain in that measure: simple forests and shallow networks outperform every graph neural network on the board, and no entrant reports uncertainty at all.

We argue that the contest framing is doubly mismatched to discovery. The first mismatch is in the labels themselves. The experimental record disagrees with itself at every level at which the disagreement has been measured. When nominally identical thiophosphate samples were measured across laboratories in a round-robin study, the reported conductivities carried relative standard deviations of 35--50\%. Activation energies for the same material spanned up to 128~meV~\cite{ohno2020interlab}. At the cell level, only 39 of 68 all-solid-state cells built by 21 groups to a common specification reached the fiftieth cycle~\cite{puls2024benchmark}. A survey of published full cells attributed the difficulty of comparing them to the interdependence of performance measures and the absence of a common reference system~\cite{randau2020benchmark}. Aggregated into training corpora, this disagreement becomes label noise of a known size. The OBELiX curators put the reproducibility of duplicated database entries at 0.63 decades root-mean-square~\cite{therrien2026obelix}. On average, a regression model cannot learn its way below the noise of its own labels. Past that floor, lower training error fits the disagreement, not the physics.

The second mismatch is in what a discovery pipeline actually consumes. A surrogate that drives acquisition decisions must do two things a bare point prediction cannot. It must generalise from composition and available structure, without a first-principles calculation per candidate. It must also report uncertainty honest enough to act on. Neither property is implied by a good $R^2$. Calibration is a separate axis from accuracy: modern networks misreport their own confidence even as their accuracy improves~\cite{guo2017calibration,lakshminarayanan2017ensembles}. When seven uncertainty methods were compared on 47{,}000 adsorption energies, all of them tied in point error while differing sharply in calibration~\cite{tran2020uq}. No method was uniformly best across chemistry datasets~\cite{hirschfeld2020uq}. Data-driven models of chemical processes raise the same question. The uncertainty of a deep neural network model of an electric submersible pump was evaluated together with its predictions~\cite{costa2024esp}, and uncertainty-aware learning was proposed both for scientific machine learning models in general~\cite{costa2023robust} and for the prediction of a batch crystallization~\cite{lima2025trust}. Generalisation is likewise overestimated by the standard random-split protocol, which lets models interpolate where discovery demands extrapolation~\cite{meredig2018cvbenchmark}. Even an accurate regressor can mis-rank candidates near the decision threshold that screening cares about~\cite{riebesell2025matbench}. We have met both failures in this domain ourselves. In earlier work, a neural conductivity model accurate to within 10\% in-distribution overestimated $\sigma$ by roughly two orders of magnitude once pushed out of range~\cite{iwakiri2025symbolic}. In active learning, the uncertainty estimate, not the point prediction, steers acquisition~\cite{lookman2019al}. A calibrated uncertainty metric has been shown to control error in such model-driven chemical discovery loops~\cite{janet2019uncertainty}.

\begin{figure}[t]\centering
\includegraphics[width=\linewidth]{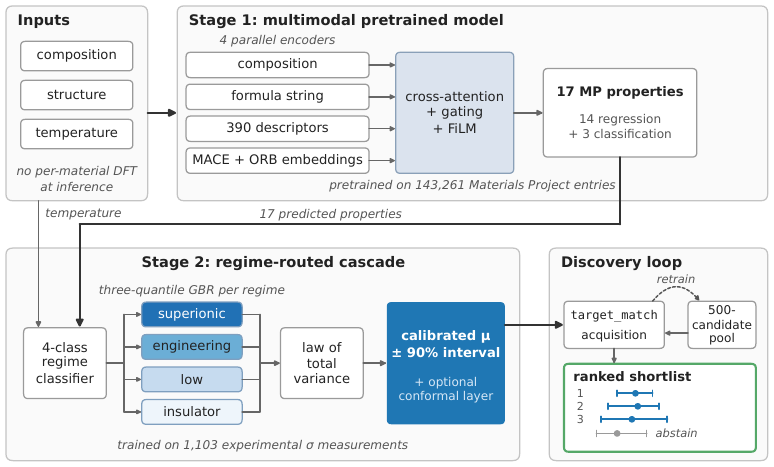}
\caption{\textbf{From composition and structure to a calibrated discovery shortlist.} Four parallel encoders (composition, formula string, 390 descriptors, and MACE+ORB graph embeddings) are fused by cross-attention, gating and FiLM and pretrained on 143{,}261 Materials Project entries. They map each material to 17 predicted properties with no per-material DFT at inference. A regime-routed cascade trained on 1{,}103 experimental measurements converts them, with temperature, into calibrated $\sigma$ estimates. A four-class regime classifier routes each material to per-regime three-quantile regressors, combined under the law of total variance, with an optional conformal layer per regime. The intervals drive target-matched acquisition (Eq.~\ref{eq:target-match}) over a 500-candidate pool, yielding a ranked shortlist with intervals on which a loop can abstain.}
\label{fig:overview}
\end{figure}

Here we build the surrogate those observations call for, and ask how much of it a search for solid electrolytes needs. A multimodal model is pretrained on 143{,}261 Materials Project entries. Its predicted materials properties feed a two-stage, regime-routed cascade trained on a curated corpus of 1{,}103 experimental measurements. The cascade emits calibrated $\sigma$ estimates with per-regime prediction intervals (Fig.~\ref{fig:overview}). Our contribution is a chain rather than a single number. (i) The cascade and a single-stage model with the same losses both rank compositions they have not seen, within the chemical families they know. At room temperature, the 10\% of rows ranked first hold five times the base rate of fast conductors ($\sigma\geq10^{-3}$~S\,cm$^{-1}$). (ii) For the target of the search, the cascade's native intervals are the narrowest of the models compared on the rows that each ranks first. At the same point accuracy as the single-stage model, they are 2.5 decades wide, against 3.5 for the single-stage model's and 3.4 for those of a quantile forest, both centred on their medians. All of them cover at least 96\% of these rows. (iii) A discovery loop built on those intervals turns predictions into candidates. At room temperature it recovers fast conductors at 2.1$\times$ the rate of random screening, and at 1.3$\times$ when entire chemical families are absent from its starting labels. The same intervals are attached to each shortlisted candidate. At room temperature and within the families of the corpus, their width tells which predicted values are close to the measurement (Sec.~\ref{sec:results-abstention}). (iv) The pretrained model can read a structure where the Materials Project holds one, and we measure what its MACE, ORB and descriptor inputs add (Sec.~\ref{sec:results-ablation}). Point accuracy is an input to this chain, and we report it as such, not as the headline. The result is a single generalist model for lithium electrolytes, deployable across the Materials Project catalogue from composition and available structure, that attaches an interval to each prediction.

\section{Methods}\label{sec:methods}

\subsection{Data and corpus curation}\label{sec:methods-data}
Two corpora support the pipeline. A Materials Project (MP) snapshot serves Stage-1 multimodal pretraining, and a curated experimental ionic-conductivity ($\sigma$) corpus assembled from three sources serves Stage-2 cascade training. From MP~\cite{jain2013materials,ong2013pymatgen} we extract 143{,}261 Li/Na/K/Mg-containing materials (convex-hull energy $\leq 0.5$~eV/atom, non-deprecated, structure available). Each material carries up to 14 regression targets and 3 classification targets. The regression targets are formation energy, energy above hull, band gap, Fermi energy, density, atomic density, volume per atom, dielectric components $\varepsilon_{\mathrm{total}},\varepsilon_{\mathrm{ionic}},\varepsilon_{\mathrm{electronic}}$, refractive index, $K_{\mathrm{VRH}}$, $G_{\mathrm{VRH}}$ and equilibrium reaction energy. The classification targets are metallicity, thermodynamic stability and direct-gap character. Before standardisation we NaN-mask out-of-physical-range elastic and dielectric labels via physical clip ranges. A 5{,}572-row battery subset of this snapshot supplies Stage-1 fine-tuning.

The $\sigma$ corpus starts from the SSE Conductivity Dataset~\cite{iwakiri2026sse}, our prior work, and adapts it to this task. That dataset harmonises literature-mined conductivities with earlier snapshots of OBELiX and of the Liverpool Ionics Dataset under a 16-bucket structural-family taxonomy. We use the 286 measurements that descend from the two curated databases. The literature-mined measurements are not used, because they record no measurement temperature. Two filters reduce the 286 measurements to 263: rows outside $10^{-12}\leq\sigma\leq10$~S\,cm$^{-1}$ and rows without an assigned structural family are dropped. The deduplication and the median collapse described below then reduce them to 179 rows, which we call the \textbf{aggregated source}. Of these 179 rows, 72 descend from the OBELiX snapshot and 107 from the Liverpool snapshot. Because the two public databases have grown since those snapshots were taken, we ingest both in full as two further sources and deduplicate them against the aggregated source by Materials Project identifier, reduced formula and formula--temperature bin. Because the sources spell formulas differently, normalised compositions are compared as well: where two sources record the same composition, temperature and conductivity, one row is kept (130 Liverpool and 35 aggregated-source rows removed). \textbf{OBELiX}~\cite{therrien2026obelix} contributes 599 entries with space group and lattice parameters, 321 of them with full crystal structures. Of these, 473 rows are retained after deduplication and the physical-range filter below. The \textbf{Liverpool Ionics Dataset}~\cite{hargreaves2022liverpool} contributes temperature-dependent $\sigma$. From it, 451 rows are retained after deduplication, the same filters and the removal of 83 glass-mix compositions (for example (Li$_2$S)$_{0.5}$((P$_2$S$_5$)$_{0.4}$(Sb$_2$S$_3$)$_{0.6}$)$_{0.5}$) that the Stage-1 featuriser cannot parse. Together the three sources yield 1{,}103 measurements after all quality control. OBELiX reports room-temperature conductivity by construction and carries no temperature column, so its rows are assigned 25~$^\circ$C. The OBELiX-snapshot rows of the aggregated source carry no temperature either and receive the same value. This assignment covers 545 of the 1{,}103 rows (473 OBELiX and 72 aggregated-source rows). Liverpool rows carry measured temperatures.

We apply four curation steps, each illustrated by an example. (i) \emph{Physical clip ranges on MP labels}: a small fraction of MP elastic and dielectric labels are numerical artefacts of unconverged DFT runs. Bulk moduli reach up to $5\times10^{10}$~GPa, eight orders of magnitude beyond any real solid. We NaN-mask these labels by physical range ($K_{\mathrm{VRH}}, G_{\mathrm{VRH}} \in (0,500)$~GPa and analogous bounds for the dielectric components), so they cannot distort the per-task standardiser during Stage-1 training. (ii) \emph{Row filtering on the $\sigma$ corpus}: we drop rows with $\log_{10}\sigma$ outside the physical design range $[-12,+1]$~S\,cm$^{-1}$. A typical casualty is an OBELiX Li$_3$PO$_4$ entry recorded at $4\times10^{-18}$~S\,cm$^{-1}$, more than five decades below the design floor. We also drop aggregated-source rows without an assigned structural family, because the family is an input of the cascade. (iii) \emph{Bulk versus total $\sigma$}: where a source paper reports both, OBELiX records the bulk value (the intrinsic property) and the total (which folds in grain-boundary resistance) in separate fields. The classification is the database's, not ours. This concerns 25 of the 473 OBELiX rows. The production corpus keeps the source's default (total) value; an ablation that switches those 25 targets to bulk moves $R^2$ by $-0.005$ (single-stage) and $-0.001$ (cascade), below our measurement resolution, so the accuracy does not depend on the choice. (iv) \emph{Median collapse} of repeated measurements: aggregated-source rows that share a Materials Project entry and a 5~$^\circ$C temperature bin are replaced by their median. At a given material and temperature the physical $\sigma$ is one number, so repeats would only weight a material by how often it was measured. The collapse keeps every distinct material and temperature bin.

The corpus is entirely lithium-conducting, so all conductivity-side claims should be read as Li-electrolyte results. The Stage-1 pretraining corpus is broader (Li/Na/K/Mg).

\subsection{Stage-1: multimodal pretrained model}\label{sec:methods-stage1}
\begin{figure}[t]\centering
\includegraphics[width=\linewidth]{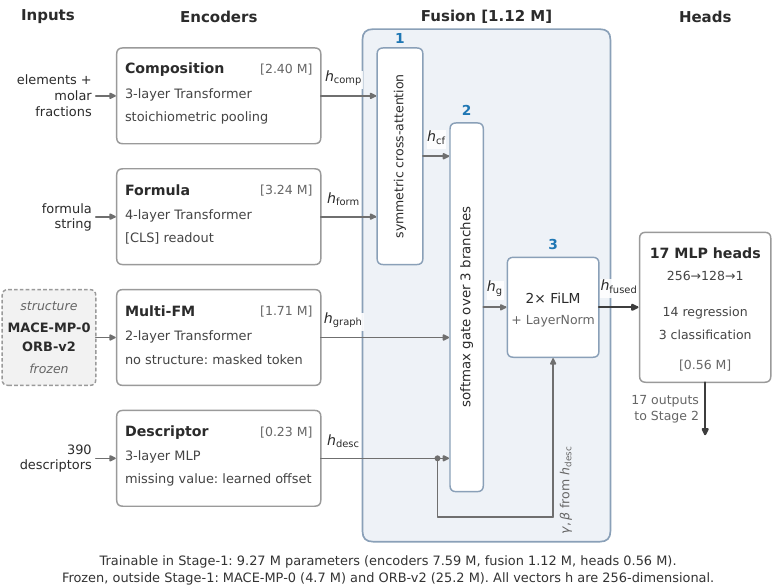}
\caption{\textbf{Stage-1 architecture: data flow from the four input views to the 17 predicted properties.} Each encoder maps one view of a material to a single 256-dimensional vector. Symmetric cross-attention merges the composition and formula-string vectors (step 1). A softmax gate combines the result with the graph-embedding and descriptor vectors (step 2). Two FiLM layers conditioned on the descriptor vector modulate the gated vector, and a layer normalisation yields the fused embedding (step 3). Seventeen two-layer heads read the fused embedding, and the cascade consumes their outputs, not the embedding. MACE-MP-0 and ORB-v2 are frozen and run once per material. When a material has no structure, the multi-FM encoder receives a learned placeholder that the attention mask excludes, and missing descriptors are replaced by learned offsets. Brackets give parameter counts.}
\label{fig:stage1}
\end{figure}

Stage-1, the multimodal pretrained model, predicts the 17 MP properties and emits a 256-dimensional fused embedding. Four parallel encoders read complementary views of each material. Three of them are a Roost-style attention-pooling composition encoder~\cite{goodall2020roost}, a Transformer~\cite{vaswani2017attention} formula encoder over the canonicalised formula string, and a multilayer-perceptron descriptor encoder over 390 Magpie composition and matminer structural features~\cite{ward2016magpie,ward2018matminer}. The fourth, a multi-foundation-model (multi-FM) encoder, fuses per-material MACE-MP-0~\cite{batatia2022mace,batatia2023macemp} and ORB-v2~\cite{neumann2024orb} graph embeddings. The four were chosen to span the representation families that materials machine learning has found complementary, so that each covers a known blind spot of another. A multimodal design was also adopted for the properties of small molecules, where a foundation model joins several representations of each molecule~\cite{Nogueira2026multipuffin} and builds on a network whose structure carries domain knowledge~\cite{santana2024puffin}. The composition encoder carries stoichiometric signal when no structure is known. The formula-string encoder sees dopant and mixing notation that composition pooling averages away. The descriptor block encodes two decades of hand-built domain knowledge~\cite{ward2016magpie,ward2018matminer}. The graph-FM branch contributes structure-aware representations learned at a scale no conductivity corpus could support~\cite{batatia2023macemp,neumann2024orb}. We claim complementarity of views as the design rationale, not optimality of this particular quartet: the encoder-level ablation that would rank them is future work (Sec.~\ref{sec:limitations}). When Stage-1 is applied to the conductivity corpus of Sec.~\ref{sec:methods-data}, 215 of its 1{,}103 rows match a Materials Project entry and carry its structure-derived inputs (graph embeddings and structural descriptors). The remaining 888 rows (451 Liverpool and 437 OBELiX rows) are featurised from composition and formula alone, with the graph branch masked as a missing modality. This is the sense in which the model reads composition and available structure. Each branch outputs a single 256-dimensional vector per material, and the four vectors are fused in three steps (Fig.~\ref{fig:stage1}). A symmetric cross-attention block first merges the composition and formula-string vectors. A learned softmax gate then combines the result with the graph and descriptor vectors. Two feature-wise affine (FiLM~\cite{perez2018film}) layers, conditioned on the descriptor vector, finally modulate the gated vector, which is layer-normalised into $\mathbf{h}_{\mathrm{fused}}\in\mathbb{R}^{256}$. Per-task 2-layer multilayer-perceptron (MLP) heads read out the fused embedding. Stage-1 holds 9.27 million trainable parameters, divided between the four encoders (7.59 million), the fusion block (1.12 million) and the 17 heads (0.56 million). MACE-MP-0 (4.7 million parameters) and ORB-v2 (25.2 million)~\cite{riebesell2025matbench} are not part of this count, because they stay frozen and run once per material to produce the cached embeddings. Training minimises a Kendall multi-task uncertainty-weighted loss~\cite{kendall2018multi} with soft physics regularisers (dielectric additivity, formation-energy sign, an elastic-stiffness bound). Training runs in three phases. The first pretrains on the full 143{,}261-row corpus. The second fine-tunes on the battery subset with discriminative learning rates. The third is a frozen-backbone recovery step for six small-$N$ tensor heads, trained on 17{,}463 tensor-bearing rows with $\sim$2\% of parameters (0.20 million) trainable.
The training scripts are part of the deposited code. The splits are as follows. The battery subset carries a fixed 80/10/10 train/validation/test split (seed 42) that every Stage-1 evaluation reuses. The 10\% test fold (557 materials) is held out from battery-subset fine-tuning and from its model selection. The two stages that read the expanded corpus do not exclude it. The expanded corpus is a superset of the battery subset, and neither pretraining (split independently, 90/5/5) nor the tensor-head recovery step (17{,}463 rows, internal 90/10 split for early stopping) removes the battery-subset test materials. The test rows that carry tensor labels ($N{=}42$ for $K_{\mathrm{VRH}}$ and $G_{\mathrm{VRH}}$; $N{=}82$ for the dielectric heads and $n$) were therefore available, with the same MP-derived labels, to both stages. The tensor-head $R^2$ values in Sec.~\ref{sec:results-ablation} are consequently in-corpus recovery diagnostics, not held-out generalisation estimates, and nothing downstream uses them as such. The overlapping rows are $\lesssim$1\% of each head's labelled training rows, and the recovery step updates only two-layer readouts over a frozen embedding ($\sim$2\% of parameters). The conductivity target $\sigma$ is absent from every Stage-1 corpus, and under the protocol of Sec.~\ref{sec:methods-eval} the Stage-1 predictions enter as fixed input features, computed identically for every row and for both comparison arms. The conductivity-side results are therefore not affected by this overlap.

For each material the cascade consumes the 14 regression predictions and the 3 classification probabilities. These 17 values are computed once and cached for every row. This decision was taken because, with the features cached, cascade evaluation requires no Stage-1 re-inference.

\subsection{Stage-2: two-stage regime-routed cascade}\label{sec:methods-stage2}
A single regressor over 13 decades of $\sigma$ predicts insulators too high and superionic conductors too low: its out-of-fold mean bias is $+1.65$ decades on insulator rows and $-0.84$ decades on superionic rows (Sec.~\ref{sec:results-cal}). Routing does not remove this bias, but it makes the doubt between regimes explicit: Stage-2 passes each material through a 4-class regime classifier before per-regime regression. The regimes are insulator $[-12,-8)$, low $[-8,-4)$, engineering $[-4,-2)$ and superionic $[-2,+1]$ in $\log_{10}$~S\,cm$^{-1}$. From here on, \emph{superionic} names this regime only, which is narrower than the class of fast-ion conductors. Each regressor therefore spans 2--4 decades rather than the full 13-decade design range. The classifier is a class-balanced gradient-boosted model. Each regime carries a three-quantile ($\alpha\in\{0.05,0.5,0.95\}$) gradient-boosted uncertainty-quantification (UQ) bundle~\cite{friedman2001greedy,pedregosa2011sklearn} trained only on its own regime's rows. Per-regime estimates are combined under the law of total variance, $\mu_{\mathrm{tot}}=\sum_k p_k\mu_k$ and $\sigma^2_{\mathrm{tot}}=\sum_k p_k(\sigma_k^2+\mu_k^2)-\mu_{\mathrm{tot}}^2$, so classification ambiguity inflates the predictive interval. The cascade consumes a 40-dimensional feature vector: the 14 predicted properties, the 3 class probabilities, a 17-column family one-hot, 5 working-ion one-hot and temperature. Since 1{,}103 rows are too few to fit a 256-dimensional input without overfitting, the Stage-1 fused embedding is not used; the cascade reads the 17 predicted values instead. The cascade is designed as a calibration device, not an accuracy device. Sec.~\ref{sec:results-cal} reports its point accuracy against a single-stage gradient-boosted regressor, and the calibration of both.

\subsection{Active-learning endpoint}\label{sec:methods-al}
The calibrated $(\mu,s)$ surrogate is built to drive an active-learning loop~\cite{lookman2019al} over a frozen pool of 500 Li-oxide/sulfide MP candidates (energy above hull $\leq 0.1$~eV/atom, non-metal; the four with a known conductivity are not shortlisted). Their family labels are read from the elements: sulfide framework, oxide framework, or unassigned if both apply. The production acquisition, which we call target-matched acquisition, scores each candidate by the proximity of its predicted interval to a target conductivity $\sigma^{*}$. For a candidate with predicted mean $\mu_i$ and standard deviation $s_i$ (both in $\log_{10}$~S\,cm$^{-1}$) the score is
\begin{equation}
a_i = -\,\bigl|\mu_i-\log_{10}\sigma^{*}\bigr| + \lambda\,\mathbf{1}\!\left[\,\bigl|\mu_i-\log_{10}\sigma^{*}\bigr|\leq 2s_i\,\right],\qquad \lambda=5,
\label{eq:target-match}
\end{equation}
and the highest-scoring candidates are acquired. The target was defined as $10^{-3}$~S\,cm$^{-1}$ (the engineering threshold), both for the production shortlist and in the discovery-recall simulations. Whether this value is enough depends on the rest of the cell. A companion work derives the requirement from a mechanistic model of a thin-film cell~\cite{Iwakiri2024model} and compares it with the record of known conductors~\cite{iwakiri2026target}. The bonus term favours candidates whose interval brackets the target over candidates whose confident mean misses it. A candidate that can still reach the target is worth a measurement; a confidently sub-target one is not. We implemented four acquisitions for comparison: random selection, maximum predictive uncertainty, upper confidence bound and expected improvement~\cite{jones1998ego}. The endpoint emits a ranked shortlist with mean $\log_{10}\sigma$, the 90\% interval, per-regime probabilities and provenance, so each candidate carries its reasoning trace. Discovery-recall simulations run on the 788 corpus rows measured or reported at 20--30~$^\circ$C, so that temperature alone does not tell which rows reach the target. Of these rows, 117 (92 compositions) reach $10^{-3}$~S\,cm$^{-1}$; we call them fast conductors. We hold out 20\% of rows, seed the surrogate with 50 labelled rows and retrain it over 15 rounds of 12 acquisitions. A regime with fewer than 20 labelled rows has no regressor and enters as its midpoint with a standard deviation of one decade; in the loop this is nearly always so for the insulator and superionic regimes. In the absent-family variant, four of the sixteen chemical families are missing from the seed rows but present in the pool, and only their fast conductors are counted. We report the share of the pool's fast conductors that the loop acquires, against random acquisition, over 100 seeds, or three for the other acquisitions. Candidates with the same score are taken in the order of the pool, which is random. Values are mean $\pm$1~s.d., with seed-level bootstrap 95\% confidence intervals on the gain ratios.

\subsection{Evaluation protocol}\label{sec:methods-eval}
The headline protocol is family-stratified 5-fold out-of-fold (OOF) cross-validation, which is close to the screening use case (predict $\sigma$ for a new doped variant given measured family members). We additionally report grouped protocols in which no Materials Project identifier (group-by-material) or no composition (group-by-composition, with formulas normalised so that different spellings match) straddles a fold boundary, and a hostile group-by-family split that holds out entire chemical families~\cite{meredig2018cvbenchmark}. The accuracy under each protocol is reported in Sec.~\ref{sec:results-protocol}. Metrics include $R^2$ and mean absolute error (MAE) in $\log_{10}\sigma$, fraction within $\pm1$ decade, per-regime 90\% interval coverage, the continuous ranked probability score (CRPS) and the recall of fast conductors at a fixed acquisition budget. The cascade's 90\% interval is $\mu\pm1.645\,s$, with each $\sigma_k$ read from the 5\% and 95\% quantiles of its regime. The interval of the single-stage baseline is read in two ways: as predicted, from its 5\% to its 95\% quantile, and centred, with the same width around its median. The centred form is that of the cascade's interval and the $(\mu,s)$ pair that Eq.~\eqref{eq:target-match} and the CRPS read, so the models are compared in it. The second baseline with intervals is a quantile regression forest~\cite{meinshausen2006quantile} on the same features and folds (500 trees, at least five rows per leaf, untuned), read in the same two ways. Ranking orders the rows by their probability of exceeding a threshold, under a normal distribution with the model's $(\mu,s)$, and is scored by the area under the receiver operating characteristic curve (AUC). The first 10\% in that order are the rows \emph{ranked first}. Interval coverage, interval width, AUC and CRPS are averaged over five random fold assignments, because the superionic regime holds only 53 rows; point accuracies refer to the first assignment. All results use fixed random seeds and regenerate from a single pipeline. We additionally run a clean nested cross-validation, with hyperparameters chosen only on inner folds, to rule out hyperparameter selection as a source of optimism in the headline accuracy (Sec.~\ref{sec:results-cal}).

Family enters the headline protocol twice: as the stratification variable of the 5-fold split and as 17 one-hot routing features inside the cascade. We therefore state precisely what the protocol does and does not control: fold assignment is a deterministic function of the family column and the random seed alone. Missing values are mapped to a sentinel category, and families with fewer rows than folds are collapsed into a single rare-family bucket so stratification is well defined. The split never reads the conductivity target or any regime label derived from it.
Within each fold, regime labels for cascade training are derived from training-fold targets only, and the regime classifier and per-regime regressors are fit exclusively on the training fold. Held-out rows are routed by the classifier's predicted regime probabilities, and a test row's true regime is never consulted in its prediction. Each row's out-of-fold prediction comes from the one fold whose models never saw it. The cascade and the single-stage baseline are trained and evaluated on identical folds, so any leniency of the protocol applies to both arms symmetrically. Because family correlates with conductivity regime, stratifying on family guarantees same-family training examples for nearly every test row and approximately balances regime composition across folds. The headline figures are therefore within-family generalisation estimates by construction. Family stratification also does not group repeated materials, so measurements of the same material at different temperatures can straddle a fold boundary in both arms. The grouped and family-disjoint protocols above close these two paths, and Sec.~\ref{sec:results-protocol} reports what each costs.
\section{Results}\label{sec:results}

\subsection{Calibration: do the two models know their own error?}\label{sec:results-cal}
\emph{Point accuracy of the two models.} On family-stratified 5-fold out-of-fold evaluation over the 1{,}103-row corpus, the regime-routed cascade reaches $R^2=0.61$ (MAE 0.89 decades; 70\% of predictions within $\pm1$ decade), while a single-stage gradient-boosted regressor trained on identical features with the cascade's own quantile losses reaches $R^2=0.62$ (71\% within $\pm1$ decade). With a squared-error loss, which gives no interval, it reaches $R^2=0.66$ (72\%). The quantile forest, the second baseline with intervals, reaches $R^2=0.57$ (68\%). Before comparing these numbers, one objection needs to be closed: a model whose hyperparameters were selected on the same folds it is scored on can, in fact, look better than it is. To test this, we ran the evaluation as a nested cross-validation, with hyperparameters chosen only on inner folds. As a result, the headline is unchanged: $R^2=0.657$ nested against $0.661$ fixed (single-stage model, squared-error loss), which supports that the accuracy is a property of the model and not of the tuning. Also, neither model is unbiased per regime: the out-of-fold mean bias is $+1.65$ decades (single-stage, squared error) and $+1.72$ (cascade) on the 89 insulator rows, and $-0.84$ and $-1.06$ on the 53 superionic rows. By point accuracy, then, the two models match.

\begin{figure}[t]\centering
\includegraphics[width=\linewidth]{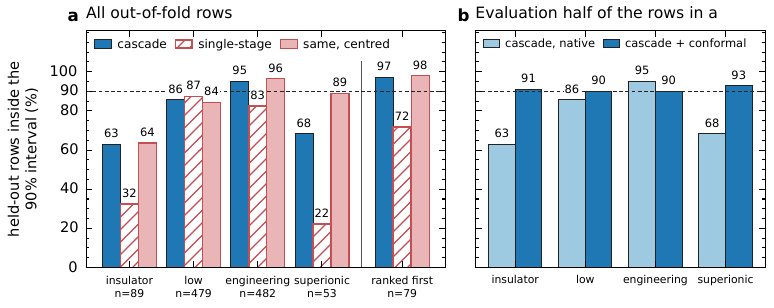}
\caption{\textbf{90\% interval coverage by conductivity regime: cascade and single-stage regressor.} (a) Fraction of held-out measurements whose $\log_{10}\sigma$ falls inside the model's native 90\% prediction interval, for the regime-routed cascade and a single-stage gradient-boosted regressor (GBR) trained on the same 40 features, whose interval is shown as predicted (quantiles) and centred on its median; the dashed line is the nominal 90\%. The group on the right holds the rows ranked first: the 10\% of room-temperature rows with the highest probability of exceeding $10^{-3}$~S\,cm$^{-1}$, on compositions absent from training. (b) Cascade coverage before (native) and after a per-regime split-conformal layer, fitted on half of the out-of-fold predictions and evaluated on the other half. Every regime reaches or exceeds nominal. Both panels are means over five fold assignments, and panel (b) also over 200 random halves of each.}
\label{fig:calibration}
\end{figure}

\emph{Coverage on the rows ranked first.} Their intervals can be compared only in the same form. The cascade's 90\% interval is centred on its mean, so the single-stage model's is read in that form as well, centred on its median, beside its raw quantiles (Sec.~\ref{sec:methods-eval}). Over all rows, the cascade's intervals cover 87\% of the held-out measurements, and the single-stage model's 78\% from its raw quantiles and 88\% centred (Table~\ref{tab:baselines}). On the rows that each model ranks first, the cascade covers \textbf{97\%}, and the single-stage model 72\% from its raw quantiles and \textbf{98\%} centred (Fig.~\ref{fig:calibration}a). These are the 10\% of room-temperature rows with the highest probability of exceeding $10^{-3}$~S\,cm$^{-1}$, the target of the discovery loop (Sec.~\ref{sec:results-al}), on compositions absent from training. In the family-stratified folds and over all temperatures, the rows ranked first for $10^{-2}$~S\,cm$^{-1}$ give 86\% for the cascade and, for the single-stage model, 64\% raw and 97\% centred. Those that Eq.~\eqref{eq:target-match} scores highest give 88\%, and 75\% raw and 98\% centred, with intervals of 2.2 decades for the cascade and 3.3 for the single-stage model.

\emph{Coverage of the superionic tail.} Rows can also be selected by the measured value, which a search does not know. The cascade then covers \textbf{68\%} (range 64--72\% over the fold assignments) of the superionic tail ($\sigma\geq10^{-2}$~S\,cm$^{-1}$), the fastest and rarest regime, and the single-stage model 22\% (21--25\%) from its raw quantiles and \textbf{89\%} centred. The raw quantiles miss by placement, not by width: the upper one lies below 28\% of the measurements on the rows ranked first and below 78\% of the superionic ones. This means that the coverage comes from the form of the interval, not from the routing.

\emph{Width on the rows ranked first.} In the same form, the widths still differ. On the rows ranked first, the cascade's intervals are \textbf{2.5 decades} wide, against 3.5 for the centred intervals of the single-stage model and 3.4 for those of the quantile forest, which cover 96\% of these rows. What the routing adds, for the target of the loop, is therefore sharpness. Limitation~(4) states its bounds (Sec.~\ref{sec:limitations}).

\begin{table}[t]
\caption{\textbf{The cascade vs.\ two baselines with intervals.} Coverage is the share of held-out measurements inside the 90\% interval, in \%, with the median width in decades in brackets. MAE is the mean absolute error of the quarter of the predictions with the narrowest intervals, in decades. RT: rows at 20--30~$^\circ$C. The cascade's interval is centred on its mean, so the centred columns are the like-for-like comparison. The rows ranked first are the 10\% (79 rows) with the highest probability of exceeding $10^{-3}$ or $10^{-2}$~S\,cm$^{-1}$; calibration is per predicted regime. Means over five fold assignments.}
\label{tab:baselines}
\setlength{\tabcolsep}{3pt}
\begin{tabular}{lccccc}
\toprule
 & Cascade & \multicolumn{2}{c}{Single-stage model} & \multicolumn{2}{c}{Quantile forest} \\
 & & quantiles & centred & quantiles & centred \\
\midrule
\multicolumn{6}{l}{\emph{Family-stratified folds}} \\
Coverage, all rows & 87 (3.15) & 78 (3.42) & 88 (3.42) & 94 (4.55) & 94 (4.55) \\
Coverage, superionic tail & 68 (2.73) & 22 (4.01) & 89 (4.01) & 63 (4.71) & 96 (4.71) \\
CRPS, RT & 0.659 & \multicolumn{2}{c}{0.692} & \multicolumn{2}{c}{0.687} \\
MAE, most confident quarter, RT & 0.38 & \multicolumn{2}{c}{0.56} & \multicolumn{2}{c}{0.31} \\
\midrule
\multicolumn{6}{l}{\emph{Compositions absent from training, RT}} \\
AUC for exceeding $10^{-3}$~S\,cm$^{-1}$ & 0.88 & \multicolumn{2}{c}{0.87} & \multicolumn{2}{c}{0.87} \\
Coverage, ranked first for $10^{-3}$ & 97 (2.47) & 72 (3.50) & 98 (3.50) & 93 (3.41) & 96 (3.41) \\
\quad after calibration & 98 (2.60) & 97 (4.13) & 98 (3.36) & 91 (3.30) & 94 (2.75) \\
Coverage, ranked first for $10^{-2}$ & 92 (3.80) & 71 (3.66) & 94 (3.66) & 94 (4.46) & 94 (4.46) \\
\quad after calibration & 93 (3.96) & 96 (4.32) & 95 (3.52) & 91 (4.38) & 93 (3.64) \\
MAE, most confident quarter & 0.44 & \multicolumn{2}{c}{0.61} & \multicolumn{2}{c}{0.35} \\
\botrule
\end{tabular}
\end{table}

\emph{Sharpness over all rows.} Coverage alone, however, is easy to buy: for example, a model that attaches a $\pm5$-decade interval to every prediction covers everything and informs nothing. The check against this is \emph{sharpness}, the width of the intervals. Over all rows, the cascade's intervals are sharper than the single-stage model's (median width 3.15 vs 3.42 decades) at nearly the same coverage in the same form (87\% and 88\%).

\emph{Calibration per regime.} Then, a lightweight per-regime split-conformal layer~\cite{vovk2005algorithmic,romano2019conformalized,angelopoulos2023conformal} brings the cascade to or near nominal coverage in every regime at both reported levels (90\% and 50\%). At 90\%, insulator coverage rises from 63\% to 91\% and superionic coverage from 68\% to 93\% on the evaluation half (Fig.~\ref{fig:calibration}b), while the coverage after calibration lands slightly above the nominal 90\%. Finally, split-conformal calibration guarantees coverage of at least the nominal level for rows drawn like those it was fitted on, so overshoot in a small stratum signals intervals slightly wider than strictly necessary, not miscalibration. In this context, two scope statements apply to these coverages. First, they are conditioned on the measured regime of each held-out row, and they are evaluated on the half of the out-of-fold predictions that was not used to fit the conformal quantile. At deployment the regime is the classifier's prediction, so a deployed layer must be calibrated per predicted regime, on data that represent the deployment distribution (Sec.~\ref{sec:results-obelix}). Second, the same conservatism has a visible price, since the two small-$N$ strata pay for it in width: at the 90\% level the median interval grows from 3.9 to 9.7 decades for insulators and from 2.7 to 4.9 decades for superionic rows. At both levels, every regime lands between 0 and 3 points above nominal.

\emph{Coverage and sharpness in one score.} The continuous ranked probability score, which rewards both coverage and sharpness and reads the $(\mu,s)$ form of both models, is nearly equal: 0.653 for the cascade against 0.658 for the single-stage model overall. It is lower for the cascade in the insulator and low regimes and higher in the engineering and superionic ones. At room temperature it is lowest for the cascade (Table~\ref{tab:baselines}).

In summary, three results stand. First, the two models reach the same point accuracy. Second, coverage does not separate them: with both intervals centred in the same way they cover the rows ranked first equally (97\% and 98\%; Fig.~\ref{fig:calibration}a), so the gap seen with raw quantiles comes from the form of the interval and not from the routing. A conformal layer per regime then brings every regime to nominal coverage (Fig.~\ref{fig:calibration}b), so the under-coverage of the extreme regimes is a matter of calibration, not of design. Third, sharpness does separate the two models: on the rows ranked first the cascade's intervals are one decade narrower. This is what the routing adds, and it is the cascade's advantage.

\subsection{Evaluation protocol: what does the headline $R^2$ measure?}\label{sec:results-protocol}
The headline protocol of Sec.~\ref{sec:methods-eval} stratifies folds by structural family and does not group repeated materials. Two paths could therefore flatter the headline $R^2$: the model could read family identity as a shortcut to the conductivity regime, and replicate measurements of the same material could sit on both sides of a fold boundary. We measured each in turn. The first path does not run through the family columns: deleting the family one-hot block costs the single-stage model only $\Delta R^2=0.005$, and therefore family identity carries little signal beyond what the Stage-1 predictions and temperature already encode. Notice that this ablation was run on the single-stage arm only. The second path is open: of the corpus rows, 10.4\% share a Materials Project identifier and 54.1\% share a composition with at least one other row (mostly the same material at other temperatures). Closing it with grouped protocols lowers the single-stage headline from $R^2=0.661$ to 0.629 under group-by-material and to 0.56 under group-by-composition (mean of the five assignments, 0.55--0.57). Also, an error decomposition attributes the group-by-composition drop to the 54.1\% of rows whose composition recurs: their MAE rises from 0.78 to 1.06 decades, while the non-recurring rows' MAE moves from 0.90 to 0.88. This means that the drop reflects the closing of the replicate-sharing path. Finally, the family-disjoint split severs the family-to-regime shortcut entirely, and point accuracy collapses to $R^2\approx0.2$ on the held-out families. In summary, the headline $R^2$ measures interpolation within known chemistry: it falls by up to 0.10 when replicates are isolated, by less than 0.01 when the family columns are removed, and to about 0.2 on held-out families. It is therefore not our evidence for generalisation. That evidence is the ranking of unseen compositions (Sec.~\ref{sec:results-al}).

\subsection{Active learning: does calibration buy discovery speed?}\label{sec:results-al}
\emph{Ranking before any loop.} Before any loop, we asked whether the models rank compositions they have not seen. With all rows of a composition in the same fold, the AUC for exceeding $10^{-3}$~S\,cm$^{-1}$ at room temperature is \textbf{0.88} for the cascade (95\% CI 0.84--0.92, bootstrap over compositions) and 0.87 for the single-stage model. The 10\% of rows ranked first hold 74\% fast conductors with either model, five times the base rate of 15\%. The ranking is more than a list of good families (AUC 0.71 and 60\%): among pairs of rows from the same family, the AUC is 0.82 for both models (95\% CI 0.72--0.88). To test how much of it needs a model, we also ranked each row by the mean $\log_{10}\sigma$ of the five room-temperature training rows nearest in composition. This gives 0.86 and 77\%, so the ranking interpolates between known compositions, as the headline $R^2$ does (Sec.~\ref{sec:results-protocol}). The predicted values can also be read as calls. Of the 63 rows that the cascade places at or above $10^{-3}$~S\,cm$^{-1}$, 84\% were measured there, against 15\% of the pool. On compositions absent from training it places 52 rows there, 92\% of them rightly. The single-stage model is right in 81\% (86\% on compositions absent from training), and the nearest compositions, at the cascade's number of calls, in 79\% (83\%).

\begin{figure}[t]\centering
\includegraphics[width=0.62\linewidth]{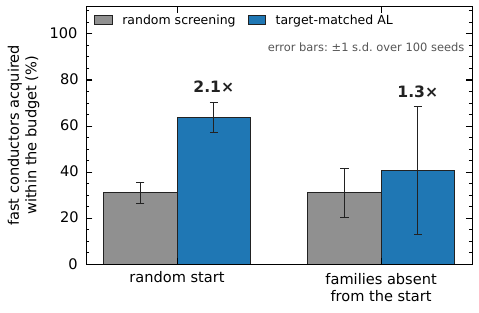}
\caption{\textbf{Target-matched active learning vs.\ random screening regarding the recall of fast conductors.} Fraction of the pool's fast conductors ($\sigma\geq10^{-3}$~S\,cm$^{-1}$) acquired within a fixed acquisition budget (50 seed rows, then 15 rounds of 12 acquisitions) on the 788 room-temperature rows of the $\sigma$ corpus, with the cascade as surrogate. Left pair: seed rows drawn at random. Right pair: four of the sixteen chemical families absent from the seed rows, recall counted on those only. The number above each pair is the recall ratio over random screening; error bars are $\pm1$ s.d.\ over 100 seeds.}
\label{fig:discovery}
\end{figure}

\emph{The loop.} Used as the surrogate in an active-learning loop~\cite{lookman2019al} with the target-matched acquisition of Sec.~\ref{sec:methods-al}, the cascade recovers fast room-temperature conductors ($\sigma\geq10^{-3}$~S\,cm$^{-1}$) at \textbf{2.1$\times$} the rate of random screening at a fixed budget (100 seeds; seed-level bootstrap 95\% CI 2.0--2.1$\times$). With one row per material (643 materials, 25 starting labels, 15 rounds of 10) the gain is 2.1$\times$ (2.0--2.1$\times$). A natural worry is that this gain merely reflects chemical interpolation, that is, the surrogate recognising near-duplicates of its training materials. To test this, we repeated the experiment with entire chemical families absent from the starting labels, and the gain on those families is \textbf{1.3$\times$} (95\% CI 1.1--1.5$\times$; Fig.~\ref{fig:discovery}). The loop therefore keeps finding fast conductors in chemistry for which it starts without a single label.

\emph{How much of the gain needs a model.} A loop can gain in two ways: by going to the right chemical family, and by choosing the right composition inside it. To separate the two, we replaced the surrogate with a rule that uses no model: it keeps the hit rate of each family among the rows labelled so far and always returns to the family with the best one, from which it draws rows at random. The rule reaches 1.9$\times$ from a random start, 1.5$\times$ on absent families, and 2.0$\times$ (1.9--2.1$\times$) with one row per material. Most of the loop's gain therefore comes from the choice of family, which needs no model. What a model adds is the choice inside a known family. The cascade leads the rule by 6 points of recall from a random start (95\% CI 4--7) and by 2 with one row per material ($-1$ to $6$). On absent families it trails the rule by 6 points ($-1$ to $13$).

\emph{Which surrogate.} Two clarifications bound what this result shows. First, the quantity demonstrated is discovery recall, the fraction of fast conductors recovered within the acquisition budget, and not regression accuracy on new chemistry, which for the cascade falls to $R^2=0.15$ on unseen families. Second, neither architecture is consistently faster. With the single-stage model as the loop's surrogate the gains are 2.1$\times$, 1.2$\times$ on absent families and 2.1$\times$ with one row per material. This changes recall by $+0.03$ from a random start (95\% CI $+0.008$ to $+0.043$) and by $-0.03$ on absent families ($-0.079$ to $+0.018$). Under the other three acquisitions the single-stage model is the faster one (three seeds). Therefore, what the cascade changes is not how fast the loop finds candidates but the interval that each of them carries.

\emph{What the interval is for.} Besides the hit rate, a discovery loop produces two outputs: a shortlist to be measured, and a decision to abstain when no candidate is worth a measurement. Both are read from the interval of each candidate, since the shortlist is ranked by Eq.~\eqref{eq:target-match}, which scores the interval, and a candidate whose interval lies below the target can be left out. The cascade's intervals leave out 312 of the 788 rows in this way, and 98.6\% of these were measured below the target, as were 85\% of all rows. The centred intervals of the single-stage model leave out 304, 98.3\% of them rightly. The production shortlist is provided for prospective validation (Availability of data and materials). Its 50 Li candidates are featurised from composition and formula alone, as 888 of the corpus rows are, and each carries its predicted conductivity, 90\% interval, per-regime probabilities and provenance.

In summary, four results stand. The models rank compositions they have not seen, within known families, at five times the base rate, and the nearest known compositions do about as well. A loop built on that ranking finds fast conductors at 2.1$\times$ the random rate, and still at 1.3$\times$ when whole families are absent from its starting labels (Fig.~\ref{fig:discovery}). Most of that gain is the choice of family, which a rule without a model also makes, and the model adds the choice within a known family. Finally, the two surrogates drive the loop about as fast (1.2--2.1$\times$ under the same acquisition), so the cascade does not buy speed: what it changes is the interval that each candidate carries, on which a decision to measure or to abstain can act.

\subsection{Interval width: does it flag the model's errors?}\label{sec:results-abstention}
\begin{figure}[t]\centering
\includegraphics[width=\linewidth]{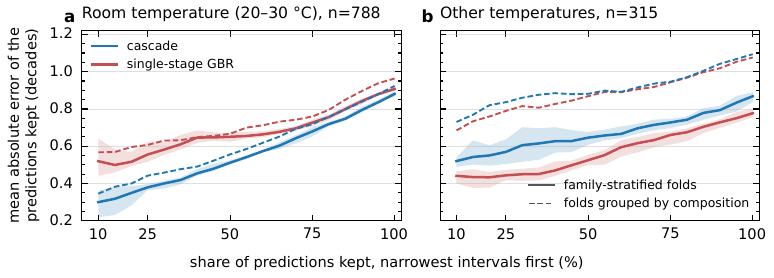}
\caption{\textbf{Mean absolute error vs.\ share of predictions kept.} Out-of-fold predictions are ranked by the width of their own 90\% interval and the widest are discarded. (a) Rows measured or reported at 20--30~$^\circ$C. (b) Rows at other temperatures. Solid lines: family-stratified folds, mean over five fold assignments (bands: range). Dashed lines: folds grouped by composition.}
\label{fig:abstention}
\end{figure}

\emph{How the width is tested.} A search must also know which predicted values to trust. The interval width can tell, but only if it is large where the model is wrong. To test this, we ranked the out-of-fold predictions of each model by their own interval width, discarded the widest, and measured the mean absolute error (MAE) of the predictions that remained (Fig.~\ref{fig:abstention}).

\emph{Whether the width follows the error.} At room temperature, the width does flag the errors. On the 788 rows measured or reported at 20--30~$^\circ$C, the error of the cascade falls from 0.88 decades with every prediction kept to 0.38 with the most confident quarter, and that of the single-stage model from 0.91 to 0.56. Averaged along the curve, the cascade's error is smaller by 0.13 decades (95\% CI 0.08--0.17, bootstrap over compositions), and it is smaller in each of the five fold assignments. The result holds on compositions absent from training (Table~\ref{tab:baselines}). The 10\% of rows that the cascade ranks first have a mean error of 0.36 decades (0.35 on compositions absent from training). The half of them with the narrowest intervals has 0.22 decades, against 0.50 for the other half (0.17 against 0.54). The narrow half is not more often at or above the target of the loop ($10^{-3}$~S\,cm$^{-1}$), however. On the 315 rows at other temperatures the order of the two models reverses (0.57 against 0.44 decades for the most confident quarter); with grouped folds they do not differ there beyond the bootstrap interval.

\emph{Where the advantage comes from.} To test whether the cascade's advantage depends on the scale of the intervals, we gave the centred intervals of each model one conformal factor per predicted regime. The average difference over all rows goes from 0.060 to 0.032 decades and stays above zero (95\% CI 0.006--0.061). The advantage goes with the disagreement between the regimes that the classifier considers possible, which makes up 77\% of the cascade's variance (Sec.~\ref{sec:methods-stage2}) and follows the error more closely than the spread within each regime (Spearman correlation 0.39 against 0.31). Routing is not the only way to such a width. The forest orders its errors at least as well, with 0.31 decades for its most confident quarter, and it does better on compositions absent from training (0.35 against 0.44; averaged along the curve, by 0.05 decades, 95\% CI 0.02--0.09).

\emph{When a family is absent.} When each of the sixteen families is withheld from training in turn, the cascade's median width on its room-temperature rows rises from 3.2 to 4.6 decades. The width does not tell, however, where the ranking is lost: the wider half of these intervals keeps an AUC for exceeding $10^{-3}$~S\,cm$^{-1}$ of 0.80, and the narrower half 0.62.

In summary, the interval width does one job and not another. It tells which predicted values to trust: at room temperature and within the families of the corpus, predictions with narrow intervals are closer to the measurement, for the cascade more than for the single-stage model (Fig.~\ref{fig:abstention}). It does not tell which materials reach the target, nor where the ranking is lost when a family is absent. The width is thus a guide to the quality of a prediction. That it makes a search cheaper is not shown here.

\subsection{Feature ablation: how much does each input matter?}\label{sec:results-ablation}
\begin{figure}[t]\centering
\includegraphics[width=0.62\linewidth]{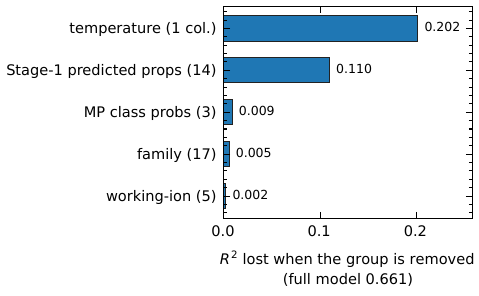}
\caption{\textbf{Loss of $R^2$ vs.\ feature group removed, single-stage regressor.} Drop in out-of-fold $R^2$ (full model 0.661, 40 features) when each feature group is removed and the single-stage gradient-boosted regressor is retrained: temperature; the 14 Stage-1 predicted properties (Stage-1 predicted props); the 3 Stage-1 class probabilities (MP class probs); the 17-column family one-hot; the 5 working-ion one-hot.}
\label{fig:ablation}
\end{figure}

\emph{Inputs on the whole corpus.} In order to know which of the 40 cascade inputs carry the signal, we performed a drop-column ablation on the single-stage regressor (full $R^2=0.661$; Fig.~\ref{fig:ablation}), in which each feature group is removed in turn and the model retrained. As a result, temperature is the dominant single feature ($\Delta R^2=0.202$) and the Stage-1 predicted-property block the second largest ($\Delta R^2=0.110$), while family, working-ion and classification-probability features can each be removed at almost no loss ($\Delta R^2\leq0.009$; the working-ion columns are constant in an all-lithium corpus). Notice that a substantial part of the aggregate $R^2$ is therefore Arrhenius temperature structure. That dependence, however, is interactive rather than standalone: temperature alone achieves $R^2=0.02$, because the corpus spans 13 decades of $\sigma$ at largely overlapping temperatures, and the predicted-property block retains a $\Delta R^2=0.062$ contribution (0.459 vs 0.397) when temperature is removed from the feature space entirely. Also, the 14 predicted properties plus temperature alone recover the full 40-feature model to within $\Delta R^2=0.02$ ($0.644$ vs $0.661$). This indicates that the Stage-1 features are a load-bearing contribution and not a temperature proxy. On the 888 rows that enter Stage-1 without any MACE-MP-0 or ORB-v2 input, removing the block lowers $R^2$ from 0.60 to 0.47, so on these rows the signal comes from composition and formula.

\emph{What structures and pretraining add.} Two tests show what the pretrained model adds, with a structure and without. To test whether it gains from a structure, we switched off the MACE, ORB and descriptor inputs of the 215 rows that carry them in the trained Stage-1 model, and repeated the evaluation. In family-stratified folds, these inputs raise the $R^2$ of the single-stage regressor on the 215 rows from 0.48 to 0.55 (from 0.64 to 0.66 on all rows), and that of the cascade from 0.38 to 0.47. The gain keeps its sign in each of ten model seeds and five fold assignments, but its 95\% intervals, from a bootstrap over the 124 compositions of these rows, include zero ($-0.02$ to $0.19$ and $-0.02$ to $0.21$). On compositions absent from training no gain can be measured: it is $-0.02$ for the single-stage regressor ($-0.13$ to $0.10$) and $+0.04$ for the cascade ($-0.09$ to $0.19$). To test whether the pretraining improves the ranking, we put 132 untrained composition statistics~\cite{ward2016magpie} in the place of the 17 Stage-1 outputs. The cascade then ranks compositions absent from training at least as well at room temperature (AUC 0.88 in both cases, 0.70 without either; 81\% against 74\% fast conductors among the rows ranked first). On this corpus, where most rows enter Stage-1 without a structure, the pretraining therefore gives no measurable gain in the ranking. What the pretrained model adds is therefore a way to read structures.

\emph{The Stage-1 heads with few labels.} Furthermore, it is possible to observe how well the Stage-1 heads behind these outputs predict the MP properties with few labels. Relative to a battery-subset-only baseline, expanded-corpus training plus the frozen-backbone recovery step lifts the six small-$N$ heads ($K_{\mathrm{VRH}}$, $G_{\mathrm{VRH}}$, $\varepsilon_{\mathrm{total}}$, $\varepsilon_{\mathrm{ionic}}$, $\varepsilon_{\mathrm{electronic}}$, $n$) from $R^2$ between $-0.74$ and $0.29$ ($0.90$ for $n$) to $R^2\geq0.72$ on the battery-subset test fold. The recovery step leaves the eight high-$N$ heads untouched. Notice that at these fold sizes the point estimates carry sampling uncertainty: approximate 95\% intervals (Fisher-$z$, matched by a parametric Monte Carlo) are 0.90--0.97 for $K_{\mathrm{VRH}}$, 0.85--0.95 for $G_{\mathrm{VRH}}$, 0.91--0.96 for $\varepsilon_{\mathrm{electronic}}$, 0.95--0.98 for $n$, 0.60--0.81 for $\varepsilon_{\mathrm{ionic}}$ and 0.63--0.83 for $\varepsilon_{\mathrm{total}}$. The recovery step's own increment on this fold is $\Delta R^2=+0.01$ to $+0.06$ per head. These values are in-corpus recovery diagnostics, not held-out estimates, for the reason given in Sec.~\ref{sec:methods-stage1}.

In summary, the inputs matter in this order. Temperature and the Stage-1 predicted properties carry the model: neither can be removed without loss, and the second is not a proxy for the first. The structure-derived inputs (MACE, ORB and descriptors) come next: on the 215 rows that have them they raise $R^2$ from 0.48 to 0.55, with the same sign in every model seed and fold assignment, although the interval of the gain still includes zero and compositions absent from training do not show it. The family, working-ion and class-probability columns can be removed at almost no loss. For the ranking, pretraining gives no measurable gain on this corpus, where most rows enter without a structure. What the pretrained model adds is the ability to read a structure where one is available.

\subsection{OBELiX benchmark: where do the two models stand on the field's leaderboard?}\label{sec:results-obelix}
\begin{figure}[t]\centering
\includegraphics[width=\linewidth]{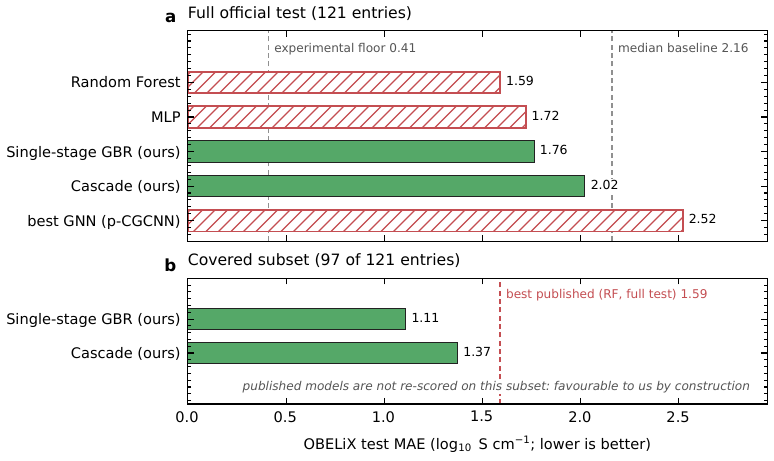}
\caption{\textbf{OBELiX test MAE: published models vs.\ this work.} Mean absolute error in $\log_{10}\sigma$ on the OBELiX official test split (lower is better). (a) Complete test set (121 entries): published models (red; Random Forest, multilayer perceptron and the best graph neural network, journal values), reference lines (grey; experimental reproducibility floor and median-prediction baseline) and our two models (green). Eight censored ``$<10^{-10}$'' labels, scored at $10^{-15}$ by the benchmark, contribute 0.52 of our 1.76. (b) The 97 test entries covered by our corpus pipeline; the dashed line is the best published full-test value. Published models are not re-scored on this subset, so panel (b) is favourable to us by construction.}
\label{fig:obelix}
\end{figure}

The OBELiX public benchmark~\cite{therrien2026obelix} ranks $\sigma$ models by test MAE ($\log_{10}$~S\,cm$^{-1}$) under a split that keeps entries from the same paper or with the same composition from straddling train and test, and no entry on its board reports uncertainty. We trained both models on the 376 official training entries that our corpus pipeline covers and scored them twice: on the 97 of 121 official test entries that it covers, and on the complete test set, where the remaining 24 entries are featurised with a numerically validated CPU re-implementation of Stage-1. On the covered 97, the single-stage model, here with the squared-error loss, reaches 1.11 and the cascade 1.37, below the best published model, a Random Forest, at 1.59. On the complete test set the comparison reverses: the single-stage model reaches 1.76 and the cascade 2.02, behind the two simple published baselines (Random Forest 1.59, MLP 1.72) but ahead of the median baseline (2.16) and every graph neural network on the board ($\geq$2.52; Fig.~\ref{fig:obelix}). Notice that the 24 uncovered entries are systematically the hardest, deep insulators down to $4\times10^{-18}$~S\,cm$^{-1}$, and therefore the covered-subset lead is a favourable-subset result, not a leaderboard win. Furthermore, an error decomposition shows the weight of a reporting convention: eight of the 24 are censored labels, reported by OBELiX only as ``$<10^{-10}$~S\,cm$^{-1}$'' and recorded in the released dataset at $10^{-15}$. The single-stage model misses these eight by 7.8 decades on average, and they alone contribute 0.52 of its 1.76 full-test MAE. As a diagnostic, and not a result we claim, clamping only these eight predictions to a flat $10^{-12}$ (our corpus's design floor) would yield a full-test MAE of 1.44. Benchmark labels, like the literature they are drawn from, carry reporting conventions and censoring choices. Finally, the intervals of both models under-cover on this out-of-distribution split. At 90\% nominal, the cascade's native intervals cover 62\% of the full test set, and the single-stage model's 67\% from its raw quantiles and 71\% centred. Notice that we report these numbers because they carry a deployment lesson: calibration learned on one corpus does not transfer across distribution shift unchanged, and the conformal layer must be refit on deployment-representative data before its intervals are acted on. In summary, on the field's own benchmark the cascade ranks mid-pack on MAE, with eight censored labels contributing 0.52 of the single-stage 1.76, and our two models remain the only entries with an interval.

\section{Discussion}\label{sec:discussion}
How much model does a search for solid electrolytes need? Sec.~\ref{sec:results} answers by setting the cascade beside simpler models at each step of a search. The single-stage model with the same losses reaches the same point accuracy and ranks unseen compositions as well (Secs.~\ref{sec:results-cal} and~\ref{sec:results-al}). The mean of the five nearest compositions ranks them about as well (AUC 0.86 against 0.88), and composition statistics rank as well as the outputs of the pretrained model (Sec.~\ref{sec:results-ablation}). In the discovery loop neither of the two models is consistently faster, and a rule without a model reaches 1.9$\times$ the random rate where the loop reaches 2.1$\times$. This means that to choose the candidate to test first, among the families that the corpus holds, a search needs little model.

The larger model adds two things. The first is a narrower interval. On the rows ranked first for the target of the loop, the cascade's native 90\% intervals span 2.5 decades, about one decade less than those of either baseline, at the point accuracy of the single-stage model (Sec.~\ref{sec:results-cal}). The use of this width in a decision is not yet shown (Limitation~(4)). A quantile forest on the same inputs, once both are calibrated, comes within 0.15 decades of it, and is a fair alternative where only that width is wanted. The second is a way to read structures. The pretrained model takes the graph embeddings of MACE-MP-0 and ORB-v2 and the descriptors where the Materials Project holds the structure. On these 215 rows they raise the $R^2$ of the single-stage regressor from 0.48 to 0.55 (95\% CI of the gain $-0.02$ to $0.19$). On compositions absent from training no gain can be measured (Sec.~\ref{sec:results-ablation}), so a search for new compositions cannot count on it yet. Only 215 of the 1{,}103 rows enter the model with a structure today, so this is the part of the model with the most room to grow as databases gain structures (see the Outlook). The families of the corpus bound all of this. Inside a family absent from training the ranking is mostly lost (Limitation~(2)). A search can therefore follow the ranking as far as the families of the corpus reach, and has to measure beyond them.

The same argument reframes the comparison with prior art, because accuracy alone does not decide which model is useful for discovery. For example, a recent specialist model, Kim et al.~\cite{kim2024phonon}, reaches $R^2=0.71$, but on 45 Li/Na conductors under leave-one-out evaluation and with per-material first-principles phonon calculations as inputs. Notice that this accuracy is available where those inputs exist; it is not available for screening across materials space. This work represents the complementary generalist: trained on 1{,}103 measurements across 16 families, with a multimodal backbone pretrained on 143{,}261 Materials Project entries, temperature-resolved and calibrated, and requiring only composition, chemical family and available structure. We therefore do not claim to beat the specialist's accuracy on its own corpus. Also, a raw $R^2$ comparison between the two would be ill-posed, because $R^2$ is variance-normalised and the two corpora differ in $\sigma$ spread. The defensible axis is instead broad applicability with an interval on each prediction, together with a discovery loop at about twice the random rate, in which the model adds up to 6 points of recall inside known families (Sec.~\ref{sec:results-al}). On the task-matched OBELiX benchmark, which ranks on MAE, the complete-coverage comparison places our models mid-pack, behind the board's two simple baselines and ahead of every graph neural network, with eight censored labels contributing 0.52 of the single-stage model's 1.76 (Sec.~\ref{sec:results-obelix}). Calibrated uncertainty remains the axis that no leaderboard entry reports. In this context, we position the pipeline as the conductivity layer of a discovery funnel, whose stability layer is occupied by the universal potentials ranked on Matbench-Discovery-style benchmarks~\cite{riebesell2025matbench}. The two layers are complementary, not competing.

\emph{Outlook.} The corpus of today limits what a larger model can show. Of its 1{,}103 rows, 215 enter the model with a structure, and 545 carry an assigned instead of a measured temperature. OBELiX holds crystal structures for 182 more rows, which Stage-1 does not read yet. As databases gain structures and measurement temperatures, models that can use them have room to improve. The gain observed here, from 0.48 to 0.55 in $R^2$ on the rows that enter with a structure and with the same sign in every seed and fold assignment, is a first sign of it. How the gain changes with the number of structures we did not measure.

How much model a search needs thus depends on what it asks. Sometimes not much: within the families of the corpus, simple models choose the candidate to test first about as well. Beyond that, sophistication brings a narrower interval on the rows ranked first and opens a way to use structural information where it is available.

\section{Limitations}\label{sec:limitations}
Five limitations are worth stating, each together with what contains it. (1) \emph{No candidate has been experimentally characterised yet.} The discovery gain of Sec.~\ref{sec:results-al} is demonstrated retrospectively, on measurements that already exist, and in simulation. This is the standard first test of an acquisition strategy, and it is the only one available before synthesis. What it leaves open is the prospective test, and the paper provides the object for it: the production shortlist of 50 Li candidates (Sec.~\ref{sec:results-al}), each with its predicted conductivity, its 90\% interval and its provenance, so that measuring even a few of them is a first prospective check of the predictions. The list is exploratory: its highest predicted mean is $1.1\times10^{-4}$~S\,cm$^{-1}$, below the target, and its predictions depend on a family label read from the elements alone. (2) \emph{Discovery recall is not regression accuracy.} Under the family-disjoint protocol the point $R^2$ on the held-out families falls to $\approx$0.2 for the single-stage model and to 0.15 for the cascade, while the loop still recovers fast conductors of absent families at 1.3$\times$ the random rate, and a rule without a model at 1.5$\times$ (Sec.~\ref{sec:results-al}). This means that the 1.3$\times$ should be read as the loop's ability to keep finding hits when the surrogate starts without labels from those families, not as a demonstration that the surrogate predicts unseen families accurately. The two properties are measured separately in this paper and must not be conflated by the reader. The ranking weakens as well: with whole families withheld, the AUC for exceeding $10^{-3}$~S\,cm$^{-1}$ at room temperature falls from 0.88 to 0.71 for the cascade (95\% CI 0.51--0.83 over families) and from 0.87 to 0.73 for the single-stage model. Inside a withheld family the cascade's AUC is 0.51 over all pairs of rows, against 0.82 when the family is known. In the six families with at least five rows on either side of the threshold it runs from 0.92 for LISICON-type conductors to 0.42 for NASICON-type ones. The cascade's 90\% intervals cover 72\% of the room-temperature measurements of the withheld families at a median width of 4.6 decades, and the centred single-stage ones 73\% at 3.8. One more qualification concerns what the family-disjoint split withholds: conductivity labels, not structures. Stage-1 was pretrained on 143{,}261 Materials Project entries, MACE-MP-0 on Materials Project relaxation trajectories~\cite{batatia2023macemp} and ORB-v2 on those trajectories and the Alexandria database~\cite{neumann2024orb}. None of these sets contains conductivity labels, so the split stays label-disjoint. Members of the held-out families, or close analogues, are likely among their structures, and we treat that overlap as present. It is an exposure of representation, not of labels. Through Stage-1 it reaches every row. Through MACE-MP-0 and ORB-v2 it reaches only the 215 rows that carry graph embeddings, which are 143 of the 788 room-temperature rows and 8 of their 117 fast conductors. All results on absent families in this paper were computed with these inputs on, and on the rows that carry them, switching these inputs off lowers $R^2$ (Limitation~(3)). On these rows, the results on absent families therefore cannot be separated from that exposure. This overlap matches the intended use, a screening campaign over the Materials Project, where every candidate has a known structure. The 1.3$\times$ measures recall on chemistry absent from the starting conductivity labels; it makes no claim about chemistry absent from the pretraining data as well. The headline $R^2$ itself is a within-chemistry estimate whose known optimisms are each measured (Secs.~\ref{sec:results-protocol} and~\ref{sec:results-ablation}). (3) \emph{The gain from the MACE, ORB and descriptor inputs rests on 215 rows, and new compositions do not show it yet.} The Stage-1 predicted-property block is load-bearing ($\Delta R^2=0.110$, Sec.~\ref{sec:results-ablation}), which establishes that the model needs it, or an equal description of the composition. The MACE-MP-0 and ORB-v2 embeddings form part of the Stage-1 input, so that signal could come mainly from them rather than from the combination of views. For 888 of the 1{,}103 rows, however, the graph branch is masked (Sec.~\ref{sec:methods-stage1}), and their Stage-1 features carry no MACE or ORB input. When the out-of-fold predictions of that ablation are scored on these rows alone, removing the block lowers $R^2$ from 0.60 to 0.47 and raises the MAE from 0.71 to 0.87 decades. The predicted-property block is therefore load-bearing without the graph embeddings. The 215 rows that do carry them lose accuracy without them. With the graph embeddings and descriptors switched off in the trained Stage-1 model, the single-stage $R^2$ goes from 0.55 to 0.48 on these rows and from 0.66 to 0.64 on all rows (Sec.~\ref{sec:results-ablation}). On the rows that enter with a structure, part of the accuracy can therefore come from these inputs, while most of the accuracy on the whole corpus does not. On compositions absent from training no gain can be measured. The descriptors also hold composition statistics beside the structural features, so the structure itself may account for only part of the gain. Whether the structural views add value for other Stage-1 targets has not been tested, nor has retraining without them, which could change the size of the gain. Both are future work. (4) \emph{The gain in sharpness is specific to the target of the loop, and its use in a decision is not yet shown.} Without the conformal layer, the cascade's intervals cover only 68\% of the superionic tail (Sec.~\ref{sec:results-cal}), and away from room temperature their width is a poorer guide to the error than the single-stage model's (Sec.~\ref{sec:results-abstention}). The gain in sharpness holds for the target of the loop, $10^{-3}$~S\,cm$^{-1}$, and not for $10^{-2}$~S\,cm$^{-1}$, where the centred single-stage intervals are the narrower ones (3.7 against 3.8 decades, and 3.5 against 4.0 after calibration, Table~\ref{tab:baselines}). At $10^{-3}$~S\,cm$^{-1}$, a forest that is centred and calibrated per predicted regime comes within 0.15 decades of the cascade (2.75 against 2.60). At equal risk, with the intervals of each model scaled by one factor until they lose 2 of the 117 fast conductors, the cascade rules out 176 of the 788 rows as below the target and the quantile forest 210. On compositions absent from training the cascade rules out 164 and the calibrated forest 142. The 95\% bootstrap intervals of both differences include zero, so the narrower range is not shown to rule out more materials. (5) \emph{The cascade does not clearly present a win in accuracy, ranking or speed.} It ties with the single-stage model of the same losses, trails the squared-error one in accuracy ($R^2$ 0.61 against 0.66), and leaves most of the loop's gain to a rule without a model (Sec.~\ref{sec:results-al}). It does give the narrowest interval on the rows ranked first (Sec.~\ref{sec:results-cal}), and the pretrained model adds a way to read structures, which raises accuracy on the rows that have one (Sec.~\ref{sec:results-ablation}).

\section{Conclusion}\label{sec:conclusion}
How much model a search for solid electrolytes needs depends on the step. To choose which unseen composition of a known family to test first, it needs little: a single-stage model does as well as the cascade at the same accuracy, and the five nearest compositions about as well. In every case, the 10\% ranked first hold about five times the base rate of fast conductors. The cascade's gain is in the interval: on the rows ranked first its native range is the narrowest, 2.5 decades against 3.5 for the single-stage model and 3.4 for a quantile forest on the same inputs. The pretrained model adds a way to read structures. On the rows that have one it raises $R^2$ from 0.48 to 0.55. New compositions do not show this gain yet, and few rows carry a structure today, so this is where better databases can change the picture. Any of these models can tell a search which candidate to test first, and only roughly what its conductivity will be: on the rows ranked first, the cascade's mean error is 0.4 decades, and its 90\% interval still spans 2.5. We therefore argue that the field should evaluate $\sigma$ surrogates by calibrated, discovery-relevant criteria, and beside simple models. A single generalist model that reads composition and available structure, and puts an interval on each prediction, can be used where the costly inputs of a specialist do not exist. Applied to a pool of 500 Materials Project candidates, its acquisition gives a shortlist of fifty, each entry carrying its predicted conductivity, a 90\% interval and a provenance trace. Measuring even a handful of these entries is the first prospective check. Finally, nothing in the recipe (regime routing, per-regime conformal calibration, uncertainty-aware acquisition) is specific to ionic conductivity. Any heavy-tailed materials property measured noisily across laboratories can be asked the same question: how much model its search needs, and what a larger one adds.

\backmatter
\section*{Declarations}
\bmhead{Availability of data and materials}
All conductivity-side results regenerate from a single reproduction bundle (curated three-source $\sigma$ corpus with Stage-1 features, Stage-1 checkpoint, cascade, production shortlist, and numbered scripts). The bundle is available at \url{https://github.com/Iwakirito/sse-cascade} (release v1.0.0); its code is released under the MIT licence and its data under the licences of their sources, listed in the bundle's README. Source databases: OBELiX, the Liverpool Ionics Dataset, and the SSE Conductivity Dataset~\cite{iwakiri2026sse}. The curated corpus with cached Stage-1 features is the reproducibility anchor: the raw Liverpool file and the Stage-1 training data are not part of the bundle.
\bmhead{Authors' contributions}
I.G.I.I.: Conceptualization, Methodology, Software, Writing -- original draft, Writing -- review \& editing. R.B.L.: Conceptualization, Writing -- review \& editing. N.M.D.: Conceptualization, Writing -- review \& editing. E.G.S.N.: Conceptualization, Writing -- review \& editing. I.B.R.N.: Conceptualization, Methodology, Writing -- review \& editing. All authors read and approved the final manuscript.
\bmhead{Funding}
Not applicable.
\bmhead{Competing interests}
The authors declare that they have no competing interests.
\bmhead{Acknowledgements}
Not applicable.
\section*{AI Use Declaration}
During the preparation of this work, the authors used AI assistants, including Claude (Anthropic, June to December 2026), to draft and edit parts of the text, to write parts of the code for data processing and figures, and to check the manuscript against the released data. The authors reviewed the output, edited it as needed, and take full responsibility for the content of this publication.
\bibliography{references}
\end{document}